\documentclass[letterpaper, 10 pt, conference]{ieeeconf}  

\IEEEoverridecommandlockouts                              

\usepackage{graphics} 
\usepackage{epsfig} 
\usepackage{amsmath} 
\usepackage{amssymb}  
\usepackage{xcolor}
\usepackage{multirow}
\usepackage{booktabs}
\usepackage{cite}
\usepackage[dvipsnames,table,xcdraw]{xcolor}

\usepackage[export]{adjustbox}
\usepackage{threeparttable}
\usepackage{subcaption} 
\usepackage{multirow}
\let\labelindent\relax
\usepackage[inline]{enumitem} 
\usepackage{newfloat}
\usepackage{listings}
\usepackage{colortbl}
\usepackage{arydshln}
\usepackage{amsfonts}
\usepackage{wrapfig}
\usepackage{amssymb}
\usepackage{pifont}
\usepackage{float}
\usepackage{bbm}
\usepackage{bm}
\usepackage{mathrsfs}  
\usepackage{tabularx}
\usepackage{graphicx}
\usepackage{fontawesome} 
\usepackage{simpleicons}
\usepackage{algorithm}
\usepackage{algorithmic}

\definecolor{mygray}{gray}{.9}
\definecolor{mygreen}{RGB}{93,173,85}
\definecolor{logocolor}{RGB}{0,207,205}
\definecolor{mycitecolor}{HTML}{3498DC}
\definecolor{mylinkcolor}{HTML}{E74D3B}
\definecolor{myurlcolor}{HTML}{980000}
\definecolor{mywarning}{RGB}{233,144,61}
\definecolor{mydarkgreen}{HTML}{6a994e}
\definecolor{green(pigment)}{rgb}{0.0, 0.65, 0.31}

\definecolor{DarkBlue}{RGB}{64,101,149}
\definecolor{azure}{rgb}{0.0, 0.5, 1.0}
\definecolor{gray}{rgb}{0.3, 0.3, 0.3}
\definecolor{DarkGreen}{RGB}{42,110,63}
\definecolor{DarkYellow}{RGB}{191,144,0}
\definecolor{DarkRed}{rgb}{0.6, 0, 0}

\usepackage[colorlinks=true,linkcolor=mylinkcolor,citecolor=mycitecolor,urlcolor=myurlcolor]{hyperref}

\newcommand{\Table}{\textcolor{mylinkcolor}{Table}}
\newcommand{\Equation}{\textcolor{mylinkcolor}{Eq.}}

\newcolumntype{x}[1]{>{\centering\arraybackslash}p{#1pt}}

\usepackage[most]{tcolorbox}
\tcbuselibrary{theorems}
\definecolor{lightgray}{gray}{.9}
\definecolor{deepgray}{gray}{.8}
\tcbset{highlight math/.append style={left=0mm,right=0mm,top=0mm,bottom=0mm, colframe=white}}

\makeatletter
\newcommand{\thickhline}{%
    \noalign {\ifnum 0=`}\fi \hrule height 1pt
    \futurelet \reserved@a \@xhline
}



\newcommand{\pub}[1]{{\color{gray}{\fontsize{4.5}{6}\selectfont {[{#1}]}}}}

\usepackage{xspace}
\makeatletter
\DeclareRobustCommand\onedot{\futurelet\@let@token\@onedot}
\def\@onedot{\ifx\@let@token.\else.\null\fi\xspace}
\def\eg{\textit{e.g}\onedot}

\definecolor{darksalmon}{rgb}{0.91, 0.59, 0.48}
\definecolor{emerald}{rgb}{0.31, 0.78, 0.47}
\definecolor{green(pigment)}{rgb}{0.0, 0.65, 0.31}
\definecolor{amaranth}{rgb}{0.9, 0.17, 0.31}
\definecolor{iris}{rgb}{0.35, 0.31, 0.81}
\definecolor{uu}{rgb}{0.95, 0.51, 0.51}
\definecolor{spirodiscoball}{rgb}{0.06, 0.75, 0.99}
\usepackage{bbding}

\definecolor{myblue}{HTML}{4594c1}
\definecolor{oursblue}{HTML}{4682b4}

\usepackage{utfsym}
\usepackage{gradient-text}

\newcolumntype{Y}{>{\centering\arraybackslash}X}

\newcommand{\SURE}{\textit{\gradientRGB{SURE}{0,0,255}{77,163,193}}}

\title{\LARGE \bf
\textit{\gradientRGB{SURE}{0,0,255}{77, 163, 193}}: Dual-\underline{S}ource \underline{U}nce\underline{r}tainty-Awar\underline{e} Historical Memory for \\ Aerial Vision-Language Navigation
}

\author{
{Heyu Sun, Hao Zhu, Wenbin Liao, Xingzhou Zhang, Wei Li, Taoying Liu}\\[3pt]
{\normalfont\ttfamily\small sunheyu25s@ict.ac.cn}
}

\begin{document}

\maketitle
\thispagestyle{empty}
\pagestyle{empty}

\begin{abstract}
Aerial vision-and-language navigation (AVLN) relies on historical observations to maintain scene context over long trajectories. However, relevance to an instruction does not guarantee the reliability of an observation. Ambiguous visual correspondences and uncertain geometric evidence can accumulate in historical memory and repeatedly interfere with subsequent target predictions. This paper presents \textbf{\SURE}, a dual-\underline{s}ource \underline{u}nce\underline{r}tainty-awar\underline{e} historical memory model that addresses explicit semantic uncertainty and implicit geometric uncertainty. Specifically, we propose Semantic Alignment Uncertainty Estimation (SAUE), which quantifies semantic mismatch and correspondence ambiguity through entropy-regularized optimal transport between RGB regions and instruction features, and Geometric Consistency Uncertainty Estimation (GCUE), which assesses geometric uncertainty using instruction-conditioned depth evidence. Both modules are trained with an auxiliary cross-modal ranking objective. Their estimates are fused into a joint reliability score to reduce the contribution of unreliable observations during historical aggregation. Furthermore, we introduce Reliability-Guided Temporal Goal Update (RGTU) to moderate abrupt target changes under low reliability during inference, without introducing trainable parameters. Experiments on the CityNav benchmark demonstrate state-of-the-art navigation performance across all evaluation splits, supporting the effectiveness of uncertainty-aware historical memory.

\end{abstract}

\section{INTRODUCTION}
Aerial vision-and-language navigation (AVLN) requires UAV agents to interpret natural-language instructions and navigate to targets in outdoor environments~\cite{liu2023aerialvln,fan2023avdn,lee2025citynav,gao2026openfly,wu2025aeroduo,jiang2025longfly,ning2026lookasidevln,liu2026gpod}.
Compared with indoor VLN benchmarks~\cite{VLN,qi2020reverie,ku2020rxr,krantz2020beyond,BEVBert,MARVAL,VLNBERT,EnvDrop+,ESceme}, AVLN involves larger spatial extents, changing aerial viewpoints, and more complex landmark relationships~\cite{wang2025traveluav}.
Recent approaches explore language-guided reasoning and spatial representations for aerial navigation~\cite{gao2024stmr,cai2025flightgpt}.
Historical context also supports long-horizon navigation, through history-aware encoding~\cite{chen2021hamt,qiao2022hop} and structured scene representations~\cite{wang2021ssm,chen2022duet,wang2023gridmm,liu2023bsg,liu2024ver}.

\begin{figure}[!t]
  \centering
  \includegraphics[width=\columnwidth]{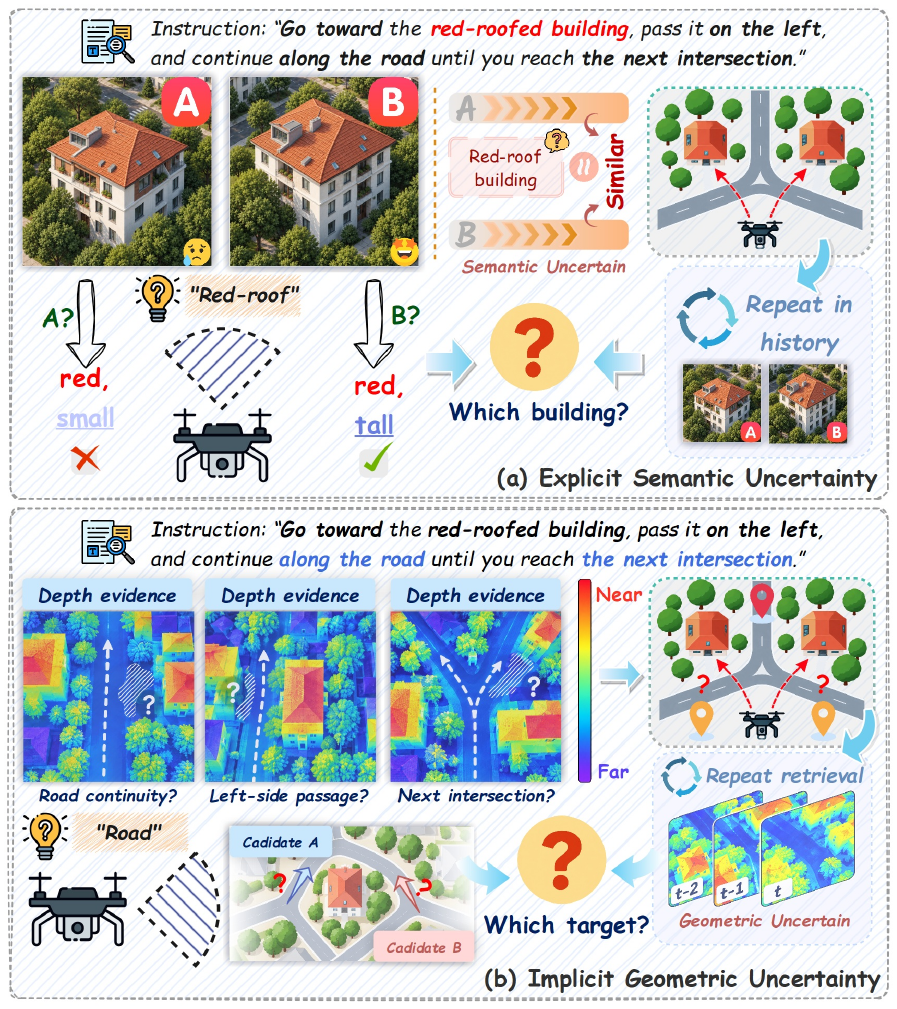}  
    \caption{\textbf{Two sources of uncertainty in AVLN.} (a) Explicit semantic uncertainty: ambiguous visual--language correspondences. (b) Implicit geometric uncertainty: insufficient depth evidence for spatial relations. Both may persist in historical memory and affect target prediction.}
    \vspace{-4pt}
  \label{fig:intro}
\end{figure}

To exploit such historical context, VLN methods have increasingly adopted explicit memory representations that keep past observations accessible during decision making, rather than relying solely on recurrent hidden states. In indoor environments, SSM~\cite{wang2021ssm} builds structured scene memory for global planning, HAMT~\cite{chen2021hamt} encodes panoramic histories with a hierarchical Transformer, and GridMM~\cite{wang2023gridmm} projects observations onto a top-down grid for instruction-conditioned retrieval. Similar ideas have been extended to aerial navigation. AerialVLN~\cite{liu2023aerialvln} encodes previous RGB-D observations and actions in recurrent hidden states, and HETT~\cite{ding2026hett} aggregates historical visual features in a spatial grid and integrates them with language and landmark information. Although these methods differ in how they represent \textit{navigation history}, they share the goal of preserving past observations to support decision making over long-horizon navigation.

Despite these advances, historical memory is not always reliable. Existing history-aware AVLN methods mainly focus on encoding and retrieving past observations, without explicitly assessing the reliability of individual memories \cite{wang2023gridmm,ding2026hett}. Consequently, instruction-conditioned retrieval may prioritize observations that are semantically relevant but perceptually unreliable. We identify two complementary sources of uncertainty underlying such unreliable historical evidence: \begin{enumerate*}[label=\textbf{\textit{(\roman*)}}, itemjoin={{; }}, itemjoin*={{; }}] \item \textbf{\textit{explicit semantic uncertainty}}, which arises when occlusions, visually similar landmarks, or insufficient visual evidence lead to ambiguous correspondences between RGB regions and instruction tokens, as shown in \textcolor{mylinkcolor}{Figure~\ref{fig:intro}(a)} \item \textbf{\textit{implicit geometric uncertainty}}, which arises when depth-derived spatial evidence cannot reliably support the geometric relations expressed by the instruction, as shown in \textcolor{mylinkcolor}{Figure~\ref{fig:intro}(b)} \end{enumerate*}. Once incorporated into historical memory, these uncertain observations may be repeatedly retrieved, causing the associated errors to progressively \textbf{\textit{accumulate}} over subsequent long-horizon navigation steps, thereby further interfering with target prediction.


These limitations raise a practical question: \textit{How can an UAV agent retain useful historical evidence while preventing uncertain observations from distorting subsequent target predictions?}

We address this question with \textbf{\SURE}, a dual-\underline{s}ource \underline{u}nce\underline{r}tainty-awar\underline{e} historical memory model for AVLN. The model assesses the reliability of observations and uses it to guide historical aggregation and target updates through three components:
\begin{enumerate*}[label=\textbf{\textit{(\roman*)}}, itemjoin={{; }}, itemjoin*={{; }}]
\item \textbf{\textit{Semantic Alignment Uncertainty Estimation}}, which quantifies explicit semantic uncertainty through the mismatch and ambiguity of RGB--instruction correspondence, measured by the cost and entropy of an optimal transport plan
\item \textbf{\textit{Geometric Consistency Uncertainty Estimation}}, which quantifies implicit geometric uncertainty by assessing whether instruction-conditioned depth evidence consistently supports the spatial relations in the instruction. These two estimates and their interaction are combined into a joint reliability score that reduces the contribution of unreliable observations during historical aggregation
\item \textbf{\textit{Reliability-Guided Temporal Goal Update}}, which reuses the current reliability score during inference to moderate abrupt target changes under low reliability and limit the influence of accumulated historical errors on subsequent predictions
\end{enumerate*}. Experiments on the CityNav~\cite{lee2025citynav} benchmark demonstrate that \textbf{\SURE} achieves strong navigation performance, highlighting the value of jointly modeling semantic and geometric uncertainty for reliable use of historical evidence in aerial navigation.

To summarize, our main contributions are as follows:

\begin{itemize}
    \item We propose \textbf{\SURE}, a dual-source uncertainty-aware historical memory model for AVLN that jointly estimates explicit semantic uncertainty and implicit geometric uncertainty from visual-language correspondence and instruction-conditioned depth evidence.

    \item We introduce a joint reliability score to regulate historical aggregation and temporal goal updates, reducing the contribution of unreliable memories and moderating abrupt target changes during inference.

    \item Experiments on the CityNav benchmark show that our method achieves state-of-the-art performance across all evaluation splits. These results demonstrate the value of uncertainty-aware historical memory.
\end{itemize}


\section{METHODOLOGY}

\begin{figure*}[!t]
  \centering
  \includegraphics[width=1\textwidth]{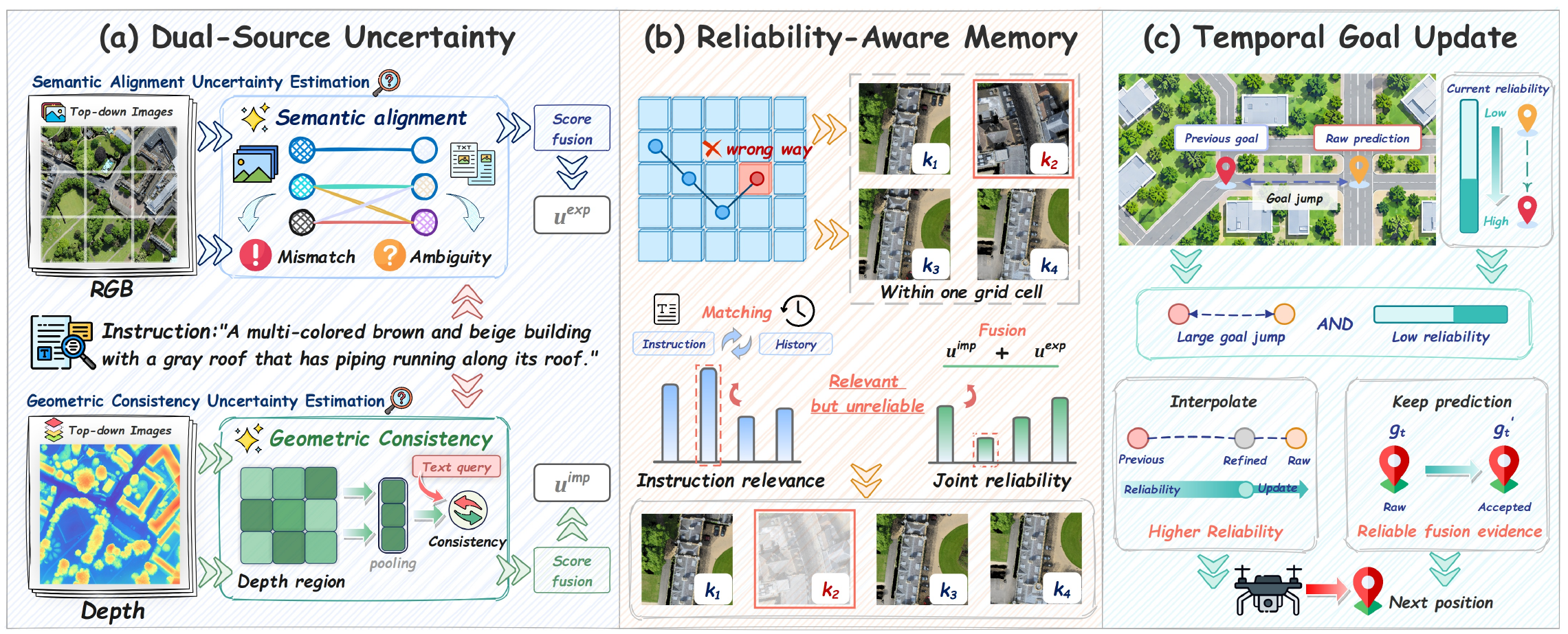}  
\caption{
\textbf{Overview of \textbf{\SURE.}}
(a) Semantic and geometric uncertainty are estimated from RGB--instruction alignment and instruction-conditioned depth evidence.
(b) Instruction relevance and joint reliability guide historical aggregation within each grid cell, reducing the contribution of unreliable observations.
(c) Temporal goal update moderates large target changes under low reliability during inference, while leaving other predictions unchanged.
}

  \label{fig:method}
\end{figure*}

\subsection{Task Formulation}
We use CityNav~\cite{lee2025citynav}, a large-scale AVLN benchmark built from real-world urban scenes. CityNav requires agents to interpret visual evidence and reason about spatial relationships between landmarks and targets, providing a suitable setting for studying semantic and geometric uncertainty in navigation. At each navigation step $t$, the agent receives an egocentric top-down RGB image $V_t$, a corresponding depth image $D_t$, and its pose $p_t=(x_t,y_t,z_t,\theta_t,\psi_t)\in\mathbb{R}^{5}$, where $(x_t,y_t,z_t)$ denotes the spatial position, and $\theta_t$ and $\psi_t$ denote the pitch and yaw angles, respectively.

The environment provides a preconstructed landmark map containing geographic priors $\mathcal{G}$. When the instruction $\mathcal{I}$ refers to a landmark (\eg, \textit{“Walsall road”}), the map specifies its location and boundary, providing a spatial reference for target localization. The agent combines these priors with the instruction and observations collected along the trajectory to guide navigation. An episode is considered successful if the agent stops within 20 navigation steps and its final horizontal position is within 20 meters of the ground-truth target:
$
\left\|\mathbf{x}^{\prime}-\mathbf{x}^{\star}\right\|_2
\leq 20\,\mathrm{m},
$
where $\mathbf{x}^{\prime}$ and $\mathbf{x}^{\star}$ denote the final UAV position and the ground-truth target position, respectively.

\subsection{Model Overview}
The overall architecture of \textbf{\SURE} is illustrated in \textcolor{mylinkcolor}{Figure~\ref{fig:method}}. The proposed Semantic Alignment Uncertainty Estimation and Geometric Consistency Uncertainty Estimation modules are detailed in \textcolor{mylinkcolor}{Section~\ref{sec:saue}} and \textcolor{mylinkcolor}{Section~\ref{sec:gcue}}, respectively. Reliability-aware historical aggregation is subsequently introduced in \textcolor{mylinkcolor}{Section~\ref{sec:history_aggregation}}. Finally, Reliability-Guided Temporal Goal Update is presented in \textcolor{mylinkcolor}{Section~\ref{sec:rgtu}}.

\subsection{Explicit Semantic Uncertainty Modeling}
\label{sec:saue}

\noindent\textbf{Semantic Alignment Uncertainty Estimation (SAUE).}
Visually similar landmarks may support several plausible matches to an instruction, while occlusion may leave insufficient evidence for a clear match. As shown in \textcolor{mylinkcolor}{Figure~\ref{fig:method}(a)}, we characterize explicit semantic uncertainty through two aspects of visual-language correspondence: \textbf{\textit{semantic mismatch}} and \textbf{\textit{matching ambiguity}}.

Let ${F}_{v}$ and ${F}_{i}$ contain $M$ regional RGB features and $N$ valid instruction features, respectively. Two independent mappings, $\phi_v$ and $\phi_l$, project the features into a common space and apply row-wise $\ell_2$ normalization. The resulting correspondence cost is
\begin{equation}
{C}
=\mathbf{1}-\phi_v({F}_{v})\phi_l({F}_{i})^{\top},
\label{eq:saue_projection}
\end{equation}
where $\mathbf{1}$ is an $M\times N$ all-ones matrix. Each entry of $C$ measures the cosine distance between a visual region and an instruction feature.

To assess these correspondences jointly, we formulate alignment as an entropy-regularized optimal transport problem~\cite{cuturi2013sinkhorn}:
\begin{equation}
P^{\star}
=
\operatorname*{arg\,min}_{Q\in\Pi}
\left\{
\langle Q,C\rangle_F
-\varepsilon H(Q)
\right\},
\label{eq:saue_ot}
\end{equation}
where \({Q}\) denotes the transport matrix to be optimized, and $\Pi$ contains nonnegative matrices with row sums $1/M$ and column sums $1/N$. These constraints assign equal total mass to each visual region and each valid instruction feature. The entropy $H({Q})=-\sum_{i,j}Q_{ij}\log Q_{ij}$ controls the spread of the correspondence, with $\varepsilon>0$ determining its regularization strength. We approximate the optimal transport plan $P^{\star}$ using log-domain Sinkhorn iterations~\cite{peyre2019computational}.

The transport cost measures how well the two modalities agree, while the transport entropy measures how broadly their correspondence is distributed. We obtain the mismatch score $a$ and ambiguity score $b$ as
\begin{equation}
\left\{
\begin{aligned}
a &= \frac{1}{2}\left\langle P^{\star}, C \right\rangle_F,\\
b &= \frac{H(P^{\star})-H_{\min}}
{H_{\max}-H_{\min}},
\end{aligned}
\right.
\quad
\begin{aligned}
H_{\min} &= \log\max(M,N),\\
H_{\max} &= \log(MN).
\end{aligned}
\label{eq:saue_statistics}
\end{equation}
The factor $1/2$ scales the cosine cost to $[0,1]$. For ambiguity, the uniform marginal constraints bound the entropy between $\log\max(M,N)$ and $\log(MN)$; subtracting the lower bound accounts for the entropy imposed by these constraints. Both scores are clipped to $[0,1]$ for numerical stability, and $b$ is set to zero when only one valid instruction feature is available.

Finally, we combine the two scores and their interaction:
\begin{equation}
u_t^{\mathrm{exp}} = f_{exp}(a,b),
\label{eq:saue_uncertainty}
\end{equation}
where $f_{exp}(\cdot)$ denotes a learnable weighted sum of the two scores and their interaction.

\subsection{Implicit Geometric Uncertainty Modeling}
\label{sec:gcue}
\noindent\textbf{Geometric Consistency Uncertainty Estimation (GCUE).}
Recognizing a landmark does not necessarily determine its spatial relationship to the target. We therefore use instruction-conditioned depth evidence to estimate implicit geometric uncertainty. We characterize this uncertainty through \textbf{\textit{geometric mismatch}} and \textbf{\textit{attention ambiguity}}.

Let $F_d\in\mathbb{R}^{R\times C_d}$ denote the $R$ spatial depth features extracted by the depth encoder, and let $F_i$ denote the instruction features defined in \Equation~\ref{eq:saue_projection}. We project the depth and instruction features into a shared space and construct an instruction query as
\begin{equation}
Z=\operatorname{Norm}\!\left(\phi_d(F_d)\right),
\:
q=\operatorname{Norm}\!\left(
\operatorname{Mean}\!\left(\phi_l^d(F_i)\right)
\right),
\label{eq:gcue_projection}
\end{equation}
where $\phi_d$ and $\phi_l^d$ are the depth and language projections, respectively. $\operatorname{Norm}(\cdot)$ denotes $\ell_2$ normalization, and $\operatorname{Mean}(\cdot)$ averages the valid instruction features.

The instruction query attends to the depth features to obtain an instruction-conditioned depth representation:
\begin{equation}
\alpha
=
\operatorname{softmax}\!\left(
\frac{Zq}{\tau_a}
\right),
\:
g=Z^{\top}\alpha,
\label{eq:gcue_attention}
\end{equation}
where $\tau_a$ controls the attention concentration, and $\alpha_r$ measures the relevance of depth region $r$ to the instruction.

We measure geometric mismatch using the cosine distance between the aggregated depth representation and the instruction query, while normalized attention entropy measures attention ambiguity:
\begin{equation}
m=\frac{1-\cos(g,q)}{2},
\:
h=-\frac{\sum_{r=1}^{R}\alpha_r\log\alpha_r}{\log R}.
\label{eq:gcue_mismatch_entropy}
\end{equation}
A larger $m$ indicates weaker geometric agreement with the instruction, while a larger $h$ indicates more ambiguous attention over the depth regions.

Attention entropy measures how broadly the attention is distributed, but does not reflect the variation among the attended depth features. We therefore further measure their dispersion around the aggregated representation:
\begin{equation}
s_r=\alpha_r\|z_r-g\|_2^2,
\:
S=\operatorname{diag}(s_1,\ldots,s_R).
\label{eq:gcue_feature_dispersion}
\end{equation}

Finally, the implicit geometric uncertainty is obtained as
\begin{equation}
u_t^{\mathrm{imp}}
=
f_{imp}(m,h),
\label{eq:gcue_uncertainty}
\end{equation}
where $f_{imp}(\cdot)$ denotes a learnable weighted sum of the two scores and their interaction.

\subsection{Dual-Source Reliability-Aware Historical Aggregation}
\label{sec:history_aggregation}

As illustrated in \textcolor{mylinkcolor}{Figure~\ref{fig:method}(b)}, instruction relevance determines which historical observations are useful, while reliability determines how much they should contribute. We therefore combine the semantic and geometric uncertainty estimates defined in \textcolor{mylinkcolor}{Eq.~\ref{eq:saue_uncertainty} and Eq.~\ref{eq:gcue_uncertainty}} into an observation reliability score.

For each historical observation $j$, we first combine the semantic and geometric uncertainty estimates as
\begin{equation}
E_j
=
\lambda_e u_j^{\mathrm{exp}}
+\lambda_d u_j^{\mathrm{imp}}
+\lambda_{ed}u_j^{\mathrm{exp}}u_j^{\mathrm{imp}},
\label{eq:joint_uncertainty}
\end{equation}
where $\lambda_e$, $\lambda_d$, and $\lambda_{ed}$ control the contributions of the two uncertainty sources and their interaction.

We then convert the uncertainty $E_j$ into a reliability score using
\begin{equation}
\rho_j
=
\rho_{\min}
+(1-\rho_{\min})\exp(-E_j),
\label{eq:joint_reliability}
\end{equation}
where $\rho_{\min}$ sets the minimum reliability. Thus, a larger uncertainty produces a smaller reliability score.

We first assign a relevance score $s_j$ to each historical observation, using its highest dot-product similarity to the projected instruction features. The scores are normalized among observations in the same grid cell~\cite{ding2026hett}:
\begin{equation}
\beta_j=
\frac{\exp(s_j)}
{\sum_{k\in\mathcal{J}_c}\exp(s_k)},
\label{eq:history_relevance}
\end{equation}
where $\mathcal{J}_c$ indexes the observations stored in cell $c$. A larger $\beta_j$ indicates greater relevance to the instruction relative to other observations in that cell.

We then combine instruction relevance and observation reliability to form the historical representation of each grid cell~\cite{ding2026hett}:
\[
\left\{(\beta_j,\rho_j,v_j)\right\}_{j\in\mathcal{J}_c}
\;\longmapsto\;
H_c\]
Here, $v_j$ denotes the projected historical feature. The relevance score $\beta_j$ determines how strongly an observation matches the instruction, while $\rho_j$ reduces the contribution of unreliable evidence.

Finally, the aggregated history is added to the candidate representation:
\begin{equation}
\tilde e_c=e_c+H_c.
\label{eq:history_candidate}
\end{equation}

\definecolor{oursbg}{HTML}{F4F8FC}
\definecolor{oursbgstrong}{HTML}{E8F1FA}



\begin{table*}[t]
\centering
\small
\caption{\textbf{Comparison with state-of-the-art methods on the CityNav benchmark}. SR is the primary evaluation metric. Underlined \underline{SR} values indicate the best results on the original CityNav dataset~\cite{lee2025citynav}, while $^{\dagger}$ denotes results on the refined dataset~\cite{ding2026hett}. \textbf{Bold} values indicate the best results.}
\label{tab:overall}
\setlength{\tabcolsep}{2.6pt}
\renewcommand{\arraystretch}{1.15}

\begin{tabular}{
    l: r!{\vrule width 0.8pt}
    c c c c:
    c c c c:
    c c c c!{\vrule width 0.4pt}
    c
}
 
\noalign{\hrule height 1.2pt}

\rowcolor{lightgray}
\multicolumn{1}{c!{\vrule width 0.4pt}}{}
&
&
\multicolumn{4}{c!{\vrule width 0.4pt}}{\textbf{Val-Seen}}
&
\multicolumn{4}{c!{\vrule width 0.4pt}}{\textbf{Val-Unseen}}
&
\multicolumn{4}{c!{\vrule width 0.4pt}}{\textbf{Test-Unseen}}
&
\\


\rowcolor{lightgray}
\multicolumn{1}{c!{\vrule width 0.4pt}}{\multirow{-2}{*}{Category}}
&
\multicolumn{1}{c!{\vrule width 0.8pt}}{\multirow{-2}{*}{Methods}}
&
NE$\downarrow$
& SR$\uparrow$
& OSR$\uparrow$
& \multicolumn{1}{c!{\vrule width 0.4pt}}{SPL$\uparrow$}
&
NE$\downarrow$
& SR$\uparrow$
& OSR$\uparrow$
& \multicolumn{1}{c!{\vrule width 0.4pt}}{SPL$\uparrow$}
&
NE$\downarrow$
& SR$\uparrow$
& OSR$\uparrow$
& SPL$\uparrow$
&
\multicolumn{1}{c}{\multirow{-2}{*}{Avg.SR$\uparrow$}}
\\

\hline\hline

\cellcolor{white} & Seq2Seq~\pub{CVPR18} & 257.1 & 1.8 & 7.8 & 1.6 & 317.4 & 0.8 & 8.8 & 0.6 & 245.3 & 1.5 & 8.3 & 1.3 & 1.4 \\

\rowcolor{gray!10}
\cellcolor{white} & CMA~\pub{ECCV20} & 240.8 & 1.0 & 9.4 & 0.9 & 268.8 & 0.7 & 7.9 & 0.6 & 252.6 & 0.8 & 9.7 & 0.8 & 0.8 \\

\cellcolor{white}\multirow{-3}{*}{Learning} & MGP~\pub{ICCV25} & 56.6 & 10.2 & 22.2 & 7.9 & 72.7 & 6.4 & 15.2 & 5.1 & 85.1 & 6.7 & 18.2 & 5.2 & 7.8 \\

\hdashline

\cellcolor{white} & NavGPT~\pub{AAAI24} & 234.5 & 0.0 & 4.3 & 0.0 & 345.5 & 0.0 & 4.5 & 0.0 & 342.9 & 0.0 & 2.4 & 0.0 & 0.0 \\

\rowcolor{gray!10}
\cellcolor{white}\multirow{-2}{*}{Zero-shot} & QwenVL~\pub{arXiv23} & 573.0 & 0.0 & 0.9 & 0.0 & 324.2 & 0.0 & 2.8 & 0.0 & 455.4 & 0.0 & 1.2 & 0.0 & 0.0 \\

\hdashline



\cellcolor{white} & AerialVLN~\pub{ICCV23} & 65.6 & 9.8 & 23.8 & 8.6 & 81.8 & 6.8 & 17.9 & 5.7 & 64.1 & 8.1 & 19.1 & 5.9 & 8.2 \\

\rowcolor{gray!10}
\cellcolor{white} & FlightGPT~\pub{EMNLP25} & 66.1 & 17.6 & 30.3 & 15.8 & 68.1 & 14.7 & 29.3 & 13.2 & 76.2 & 21.2 & 35.4 & 19.2 & 17.8 \\

\cellcolor{white} & FLAME~\pub{AAAI25} & 59.3 & 19.4 & 29.5 & 17.2 & 69.6 & 14.8 & 28.3 & 13.9 & 80.4 & 20.8 & 32.4 & 19.2 & 18.4 \\

\rowcolor{gray!10}
\cellcolor{white} & DroneNav~\pub{Neuro26} & 54.3 & 18.9 & 36.7 & 17.4 & 63.5 & 15.1 & 25.8 & 13.3 & 74.9 & 22.5 & 30.2 & 20.4 & 18.8 \\

\cellcolor{white} & GeoNav~\pub{PR26} & 58.6 & 21.8 & 39.9 & 12.3 & 64.1 & 16.9 & 35.5 & 9.9 & 73.5 & 25.9 & 41.6 & 16.0 & 21.5 \\

\rowcolor{gray!10}
\cellcolor{white} & HETT~\pub{AAAI26} & 45.2 & 25.2 & 48.4 & 23.0 & 62.1 & 17.5 & 25.1 & 14.5 & 72.9 & 23.0 & 39.3 & 17.0 & 21.9 \\

\cellcolor{white} & HTNav~\pub{CVPR26} & 47.2 & \underline{28.3} & 47.9 & 25.1 & 59.8 & \underline{15.9} & 34.4 & 13.6 & 68.5 & \underline{22.2} & 41.0 & 19.6 & \underline{22.1} \\

\rowcolor{gray!10}
\cellcolor{white}\multirow{-10}{*}{Agentic} & HETT{$^{\dagger}$}\pub{AAAI26} & 38.6 & 29.0 & 48.3 & 24.4 & 53.1 & 18.7 & 35.2 & 15.5 & 42.7 & 25.7 & 46.6 & 20.8 & 24.5 \\

\hline
\rowcolor{oursbg}
\rule[-1.1ex]{0pt}{3.8ex} \cellcolor{white} & \multicolumn{1}{c!{\vrule width 0.8pt}}{\textbf{\SURE}} & 38.6 & \underline{28.9}{\tiny\color{RedOrange}$\uparrow$0.6} & 47.9 & 24.6 & 57.3 & \underline{19.5}{\tiny\color{RedOrange}$\uparrow$3.6} & 33.5 & 16.6 & 43.5 & \underline{27.8}{\tiny\color{RedOrange}$\uparrow$5.6} & 46.6 & 22.8 & \underline{25.4}{\tiny\color{RedOrange}$\uparrow$3.3} \\

\rowcolor{oursbgstrong}
\rule[-1.1ex]{0pt}{3.8ex} \cellcolor{white}\multirow{-2}{*}{Ours} & \multicolumn{1}{c!{\vrule width 0.8pt}}{\textbf{ \SURE}$^{\dagger}$} & \textbf{37.8} & \textbf{30.5}{\tiny\color{RedOrange}$\uparrow$1.5} & \textbf{48.8} & \textbf{26.3} & \textbf{52.9} & \textbf{20.2}{\tiny\color{RedOrange}$\uparrow$1.5} & \textbf{36.6} & \textbf{17.7} & \textbf{40.1} & \textbf{30.8}{\tiny\color{RedOrange}$\uparrow$5.1} & \textbf{50.7} & \textbf{26.4} & \textbf{27.2}{\tiny\color{RedOrange}$\uparrow$2.7} \\

\noalign{\hrule height 1.2pt}

\end{tabular}
\end{table*}

\definecolor{oursbg}{HTML}{F4F8FC}
\definecolor{oursbgstrong}{HTML}{E8F1FA}

\begin{table*}[t]
\centering
\small
\caption{\textbf{Comparison with state-of-the-art methods on the CityNav test-unseen split across the Easy, Medium, and Hard subsets}. SR is the primary evaluation metric. \textbf{Bold} values indicate the best results.}
\label{tab:difficulty}
\setlength{\tabcolsep}{3.6pt}
\renewcommand{\arraystretch}{1.15}

\begin{tabular}{
    r!{\vrule width 0.8pt}
    c c c c:
    c c c c:
    c c c c!{\vrule width 0.4pt}
    c
}

\noalign{\hrule height 1.2pt}

\rowcolor{lightgray}
\multicolumn{1}{c!{\vrule width 0.8pt}}{}
&
\multicolumn{4}{c!{\vrule width 0.4pt}}{\textbf{Easy}}
&
\multicolumn{4}{c!{\vrule width 0.4pt}}{\textbf{Medium}}
&
\multicolumn{4}{c!{\vrule width 0.4pt}}{\textbf{Hard}}  
&
\\

\rowcolor{lightgray}
\multicolumn{1}{c!{\vrule width 0.8pt}}{\multirow{-2}{*}{Methods}}
&
NE$\downarrow$
& SR$\uparrow$
& OSR$\uparrow$
& \multicolumn{1}{c!{\vrule width 0.4pt}}{SPL$\uparrow$}
&
NE$\downarrow$
& SR$\uparrow$
& OSR$\uparrow$
& \multicolumn{1}{c!{\vrule width 0.4pt}}{SPL$\uparrow$}
&
NE$\downarrow$
& SR$\uparrow$
& OSR$\uparrow$
& SPL$\uparrow$
&
\multicolumn{1}{c}{\multirow{-2}{*}{Avg.SR$\uparrow$}}
\\

\hline\hline


Seq2Seq~\pub{CVPR18} & 238.8 & 3.07 & 14.70 & 2.64 & 246.5 & 0.43 & 3.87 & 0.38 & 253.1 & 0.48 & 4.38 & 0.44 & 1.5 \\

\rowcolor{gray!10}
CMA~\pub{ECCV20} & 260.7 & 0.49 & 16.69 & 0.44 & 241.2 & 1.10 & 7.67 & 1.09 & 253.8 & 0.96 & 1.64 & 0.95 & 0.8 \\

MGP~\pub{ICCV25} & 98.9 & 6.15 & 39.89 & 5.48 & 90.9 & 6.29 & 21.47 & 6.21 & 90.0 & 6.80 & 12.10 & 6.78 & 6.7 \\

\rowcolor{gray!10}
GeoNav~\pub{PR26} & 66.1 & 26.11 & 40.17 & 15.29 & 53.8 & 22.90 & 39.67 & 17.19 & 68.9 & 16.79 & 22.92 & 12.58 & 21.9 \\

HTNav~\pub{CVPR26} & 68.9 & 19.99 & 45.18 & 14.94 & 68.2 & 20.40 & 39.44 & 18.69 & 68.1 & 21.91 & 34.14 & 21.11 & 22.2 \\

\rowcolor{gray!10}
HETT~\pub{AAAI26} & 41.08 & 28.58 & 51.43 & 20.38 & 44.13 & 24.02 & 45.02 & 20.93 & 45.36 & 23.22 & 41.92 & 21.28 & 25.7 \\

\hline

\rowcolor{oursbgstrong}
\multicolumn{1}{c!{\vrule width 0.8pt}}{\rule[-1.1ex]{0pt}{3.8ex}\textbf{\SURE}} & \textbf{40.75} & \textbf{31.49}{\tiny\color{RedOrange}$\uparrow$2.9} & \textbf{53.39} & \textbf{24.27} & \textbf{40.68} & \textbf{30.01}{\tiny\color{RedOrange}$\uparrow$6.0} & \textbf{48.87} & \textbf{26.89} & \textbf{39.81} & \textbf{31.33}{\tiny\color{RedOrange}$\uparrow$8.1} & \textbf{49.18} & \textbf{29.16} & \textbf{30.8}{\tiny\color{RedOrange}$\uparrow$5.1} \\

\noalign{\hrule height 1.2pt}

\end{tabular}
\end{table*}

\subsection{Auxiliary Uncertainty Learning}
\label{sec:uncertainty_learning}

Since direct uncertainty annotations are unavailable, we train the two uncertainty estimators using relative cross-modal consistency. For the semantic branch, the matched RGB--instruction pair $(F_v,F_i)$ is treated as a positive example, while a negative pair is constructed by cyclically shifting the instruction features within the mini-batch. The same strategy is applied to the depth--instruction pair $(F_d,F_i)$ for the geometric branch.

For each branch $k\in\{\mathrm{exp},\mathrm{imp}\}$, the matched pair is expected to have lower uncertainty than the mismatched pair. We enforce this ordering with a margin-based ranking loss:
\begin{equation}
\mathcal{L}_{\mathrm{rank}}^k
=
\frac{1}{|\mathcal{A}|}
\sum_{j\in\mathcal{A}}
\left[\gamma_k+u_j^+-u_j^-\right]_+,
\label{eq:uncertainty_rank}
\end{equation}
where $u_j^+$ and $u_j^-$ denote the uncertainty scores of the positive and negative pairs, respectively, $\gamma_k$ is the ranking margin, and $[x]_+=\max(x,0)$.

The two ranking objectives are combined as
\begin{equation}
\mathcal{L}_{\mathrm{aux}}
=
\omega_{\mathrm{exp}}\mathcal{L}_{\mathrm{rank}}^{\mathrm{exp}}
+
\omega_{\mathrm{imp}}\mathcal{L}_{\mathrm{rank}}^{\mathrm{imp}},
\label{eq:auxiliary_objective}
\end{equation}
where $\omega_{\mathrm{exp}}$ and $\omega_{\mathrm{imp}}$ control the contributions of the semantic and geometric branches.

The auxiliary objective is added to the original navigation loss~\cite{ding2026hett}:
\begin{equation}
\mathcal{L}_{\mathrm{total}}
=
\lambda_{\mathrm{IL}}
\left(
\mathcal{L}_{\mathrm{nav}}
+
\mathcal{L}_{\mathrm{aux}}
\right),
\label{eq:training_objective}
\end{equation}
where $\lambda_{\mathrm{IL}}$ is the imitation-learning scale.

\subsection{Reliability-Guided Temporal Goal Update}
\label{sec:rgtu}
\noindent\textbf{Reliability-Guided Temporal Goal Update (RGTU).}
Reliability-aware aggregation reduces the contribution of uncertain history, but residual errors may still cause abrupt changes in the predicted target. We therefore also use reliability after prediction to regulate temporal goal updates. As shown in \textcolor{mylinkcolor}{Figure~\ref{fig:method}(c)}, this inference-time adjustment combines the previous accepted goal with the current prediction only when the evidence is unreliable and the target displacement is large.

Let $\hat g_t\in[0,1]^2$ denote the predicted target in normalized global map coordinates, and let $\tilde g_{t-1}$ denote the previously accepted target. Using the current observation reliability $\rho_t$ from \Equation~\ref{eq:joint_reliability}, we define the target displacement and update rate as
\begin{equation}
\begin{aligned}
\Delta_t
&=\|\hat g_t-\tilde g_{t-1}\|_2,\\
\eta_t
&=\eta_{\min}+(1-\eta_{\min})\rho_t,
\end{aligned}
\label{eq:rgtu_trigger}
\end{equation}
where $0<\eta_{\min}\leq1$ sets the minimum contribution of the current prediction. Higher reliability gives a larger update rate and places more weight on the newly predicted target.

We trigger interpolation only when both $\Delta_t>\delta_g$ and $\rho_t<\tau_{\rho}$ hold. Here, $\delta_g$ is a displacement threshold in normalized map coordinates, and $\tau_{\rho}$ is a reliability threshold. The accepted target is
\begin{equation}
\tilde g_t=
\begin{cases}
(1-\eta_t)\tilde g_{t-1}+\eta_t\hat g_t,
&\text{if triggered},\\
\hat g_t,
&\text{otherwise}.
\end{cases}
\label{eq:rgtu_update}
\end{equation}
The first prediction is accepted directly because no previous goal is available. For later active steps, reliable predictions and small target changes remain unchanged. When interpolation is triggered, the refined target lies between the previous accepted goal and the raw prediction. The positive update rate retains a contribution from the new prediction rather than simply holding the previous goal; it does not impose a fixed UAV movement distance. The update introduces no trainable parameters and changes neither the training objective nor the direction and progress predictions.

\section{EXPERIMENTS}
\subsection{Experimental Settings}
\noindent\textbf{1) Datasets.}
We evaluate \textbf{\SURE} on the original CityNav benchmark~\cite{lee2025citynav} and its refined version~\cite{ding2026hett}. The original dataset contains 5,850 target objects and 32,637 instruction--trajectory pairs collected through human demonstrations. It comprises four splits: Training, Validation Seen, Validation Unseen, and Test Unseen. Evaluation episodes are further grouped into Easy, Medium, and Hard subsets according to the straight-line distance between the starting position and the target~\cite{fan2026htnav}. The refined version corrects landmark annotations and removes 311 instruction--trajectory pairs without valid landmark references, retaining 32,326 pairs.

The navigation environment uses orthographic RGB and depth images generated from SensatUrban point clouds~\cite{hu2022sensaturban}, covering 13 urban blocks in Birmingham and 33 in Cambridge. These images provide the visual and geometric observations available to the UAV during navigation. Geographic priors, including landmark locations and polygon boundaries, are obtained from CityRefer~\cite{miyanishi2023cityrefer}.

\noindent\textbf{2) Evaluation Metrics.}
We report four standard navigation metrics~\cite{VLN}: Navigation Error (NE), Success Rate (SR), Oracle Success Rate (OSR), and Success weighted by Path Length (SPL). NE measures the mean horizontal distance between the final agent position and the target. SR is the percentage of episodes ending within 20 meters of the target, while OSR measures the percentage that reach this threshold at any point along the trajectory. SPL evaluates navigation success while accounting for path efficiency.

\noindent\textbf{3) Implementation Details.}
In our experiments, RGB features are extracted using Darknet~\cite{redmon2018yolov3}, while instructions are encoded with BERT~\cite{devlin2019bert}. Depth features are obtained from a ResNet-50 encoder initialized with DD-PPO pretraining~\cite{wijmans2020ddppo}. The historical grid size~\cite{ding2026hett} is set to $5\times5$, and both uncertainty branches use 256-dimensional projection spaces. The model is trained for 5 epochs on a single NVIDIA A100 GPU using Adam~\cite{kingma2015adam}, with a batch size of 12 and a learning rate of $10^{-4}$.
For SAUE, we use seven Sinkhorn iterations~\cite{cuturi2013sinkhorn} with an entropy regularization coefficient of 0.1. The attention temperature in GCUE is set to 0.1. Both auxiliary ranking losses use a margin of 0.1 and a weight of 0.05. We set the reliability floor to 0.2, with $\lambda_e=\lambda_d=0.5$ and $\lambda_{ed}=0.25$.
The UAV altitude is fixed at 50 meters, and each episode contains at most 20 navigation steps. During inference, RGTU uses a minimum update rate of 0.5, a target displacement threshold of 0.1, and a reliability threshold of 0.8. The displacement threshold is measured in normalized map coordinates.

\begin{figure}[!t]
  \centering
  \includegraphics[width=\columnwidth]{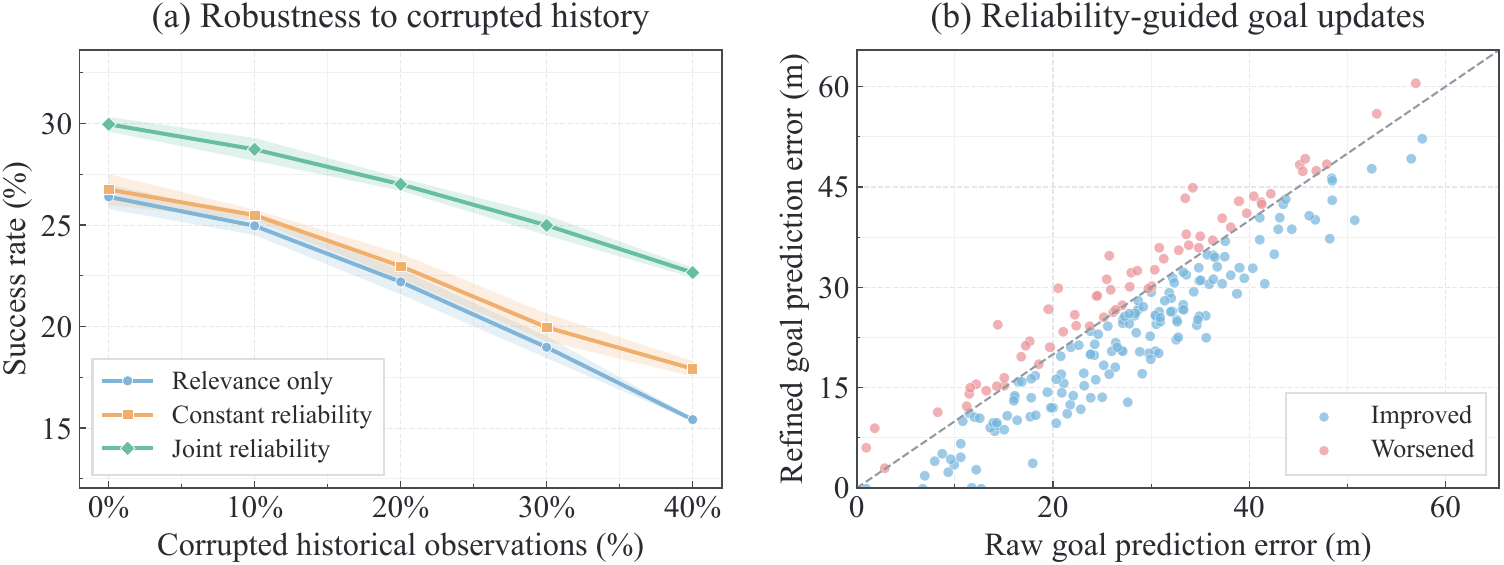}  
\caption{\textbf{Quantitative analysis of reliability-aware navigation.} (a) Navigation performance under increasing historical corruption. Shaded bands indicate standard deviations across seeds. (b) Goal prediction errors before and after reliability-guided updates. Points below the diagonal indicate reduced errors.}
\label{fig:quantitative}

\end{figure}

\subsection{Comparison with State-of-the-Art}
\noindent\textbf{1) Overall Comparison.}
\textcolor{mylinkcolor}{\Table~\ref{tab:overall}} reports navigation results on Val-Seen, Val-Unseen, and Test-Unseen. We compare three groups of baselines: learning-based methods (Seq2Seq, CMA, and MGP), zero-shot methods (NavGPT and QwenVL), and agentic methods (AerialVLN, FlightGPT, FLAME, DroneNav, GeoNav, HETT, and HTNav). On the original CityNav dataset, \textbf{\SURE} achieves SR of 28.9\%, 19.5\%, and 27.8\%, with absolute gains of 0.6\%, 3.6\%, and 5.6\% over HTNav~\cite{fan2026htnav}, respectively. HTNav has the highest average SR among the original-setting baselines, and our method raises this average from 22.1\% to 25.4\%. On the test-unseen split, NE decreases from 68.5 to 43.5 meters, while SPL increases from 19.6\% to 22.8\%.

On the refined CityNav dataset, \textbf{\SURE}$^{\dagger}$ achieves absolute SR gains of 1.5\%, 1.5\%, and 5.1\% over HETT$^{\dagger}$~\cite{ding2026hett} across the same three splits. Average SR increases from 24.5\% to 27.2\%. On the test-unseen split, SPL rises from 20.8\% to 26.4\%, an absolute gain of 5.6\%, while NE decreases by 2.6 meters. These results show improvements in both target localization and path efficiency across the two data settings.

\noindent\textbf{2) Comparison across Task Difficulties.}
\textcolor{mylinkcolor}{\Table~\ref{tab:difficulty}} reports results on the Easy, Medium, and Hard subsets of the test-unseen split, the most challenging evaluation split in CityNav. \textbf{\SURE} achieves SR of 31.49\%, 30.01\%, and 31.33\%, with absolute gains of 2.91\%, 5.99\%, and 8.11\% over HETT~\cite{ding2026hett}, respectively. The corresponding absolute SPL gains are 3.89\%, 5.96\%, and 7.88\%. On Hard tasks, our method reduces NE from 45.36 to 39.81 meters while raising SPL from 21.28\% to 29.16\%. The larger gains on Medium and Hard tasks suggest that uncertainty-aware historical memory is particularly beneficial for long-horizon navigation.

\begin{table}[!h]
\small
\caption{\textbf{Ablation experiments of key components.}
All entries refer to the test-Unseen split.
$\Delta$ denotes SR gains over Baseline + Depth in percentage points.}
\centering

\renewcommand{\arraystretch}{1.1}
\setlength{\tabcolsep}{2pt}
\newcolumntype{Y}{>{\centering\arraybackslash}X}

\begin{tabularx}{\columnwidth}{l!{\vrule width 0.8pt}YYY!{\vrule width 0.8pt}Yl}

\noalign{\hrule height 1.2pt}

\rowcolor{lightgray}
\multicolumn{1}{c!{\vrule width 0.8pt}}{Methods}
& NE$\downarrow$
& OSR$\uparrow$
& SPL$\uparrow$ 
& SR$\uparrow$
& $\Delta$
\\

\hline\hline

Baseline & 42.7 & 46.6 & 20.8 & 25.7 & -- \\

+ \textit{\textbf{Depth}}
& 43.1 & 47.1 & 21.5 & 26.3 & -- \\

\hdashline

+ \textit{\textbf{SAUE}}~\textcolor{mylinkcolor}{\S}\ref{sec:saue}
& 41.5 & 48.1 & 22.8 & 28.1 & \textcolor{green(pigment)}{+1.8} \\

+ \textit{\textbf{GCUE}}~\textcolor{mylinkcolor}{\S}\ref{sec:gcue}
& 42.3 & 47.2 & 22.1 & 27.1 & \textcolor{green(pigment)}{+0.8} \\

+ \textit{\textbf{Aggregation}}~\textcolor{mylinkcolor}{\S}\ref{sec:history_aggregation}
& 40.5 & 49.9 & 25.2 & 29.8 & \textcolor{green(pigment)}{+3.5} \\

+ \textit{\textbf{RGTU}}~\textcolor{mylinkcolor}{\S}\ref{sec:rgtu}

& \textbf{40.1}
& \textbf{50.7}
& \textbf{26.4}
& \textbf{30.8}
& \textcolor{green(pigment)}{+4.5}
\\

\noalign{\hrule height 1.2pt}

\end{tabularx}

\label{tab:abla}
\end{table}

\begin{figure*}[!t]
  \centering
  \includegraphics[width=0.85\textwidth]{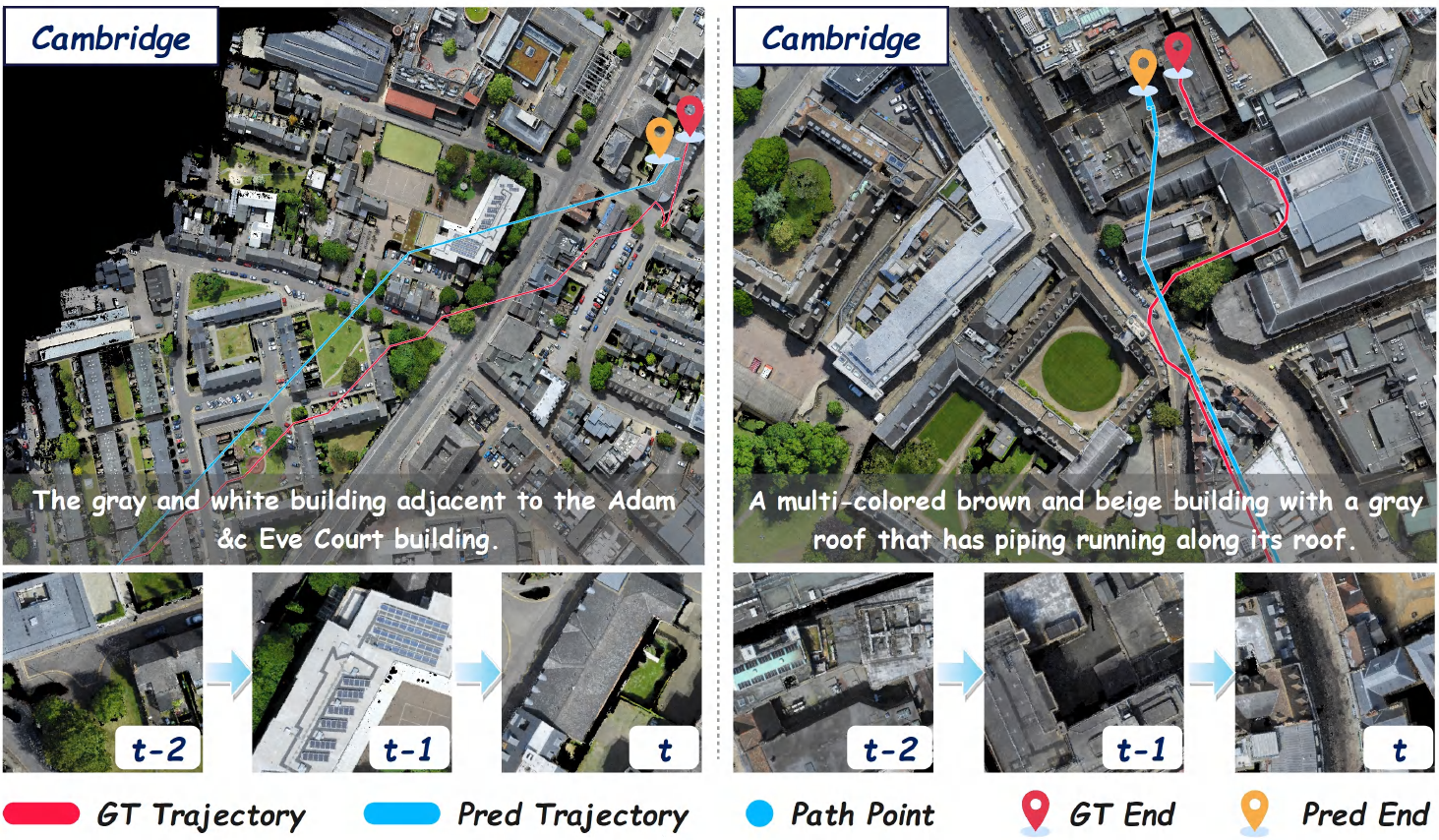}  
\caption{\textbf{Long-horizon navigation on the test-unseen split.} Two examples in Cambridge compare ground-truth trajectories (\textcolor{red}{red}) with predicted trajectories (\textcolor{blue}{blue}). \textcolor{red}{Red} and \textcolor{orange}{orange} pins mark the ground-truth and predicted endpoints, respectively. The lower panels show observations at three consecutive navigation steps.}

  \label{fig:keshihua}
\end{figure*}

\subsection{Quantitative and Qualitative Analysis}
\textbf{1) Quantitative Analysis of Reliability-Aware Navigation.}
\textcolor{mylinkcolor}{Figure~\ref{fig:quantitative}(a)} compares three historical aggregation strategies under increasing corruption. Joint reliability consistently achieves higher SR than relevance-only aggregation and constant reliability weighting. Its advantage becomes more pronounced as corruption increases, suggesting that observation-dependent reliability helps limit the influence of unreliable history beyond uniform downweighting.

\textcolor{mylinkcolor}{Figure~\ref{fig:quantitative}(b)} compares goal prediction errors before and after RGTU at steps where the update is triggered. Most points lie below the diagonal, indicating reduced prediction errors, although some updates increase them. Together, these trends suggest that reliability-aware aggregation and temporal goal updates help address unreliable evidence during memory retrieval and target prediction, respectively.

\noindent\textbf{2) Qualitative Analysis of Long-horizon Navigation.}
To examine navigation behavior over long distances, we visualize two Test-Unseen episodes in Cambridge. As shown in \textcolor{mylinkcolor}{Figure~\ref{fig:keshihua}}, our predicted endpoints lie close to the ground-truth destinations in both examples. The predicted trajectories also take more direct routes, avoiding several turns present in the reference trajectories. The consecutive observations below each example show the changing local views during navigation. These cases illustrate that our method can approach the intended targets without closely reproducing the reference paths, supporting the quantitative gains in navigation success and path efficiency.

\subsection{Ablation Study}
\noindent\textbf{1) Effect of Key Components.}
To examine how uncertainty estimation, historical aggregation, and temporal goal updates contribute to navigation, we conduct ablation experiments On the test-unseen split. We use Baseline + Depth as the reference to distinguish the benefits of uncertainty modeling from those of additional geometric input. As shown in \textcolor{mylinkcolor}{Table~\ref{tab:abla}}, adding depth alone improves SR from 25.7\% to 26.3\%, but slightly increases NE from 42.7 to 43.1 meters. This suggests that additional geometric information does not necessarily lead to more accurate target localization.

Adding SAUE or GCUE individually raises SR to 28.1\% or 27.1\%, corresponding to gains of 1.8 and 0.8 percentage points over the reference. Both components also improve SPL and reduce NE, supporting the value of assessing the reliability of semantic and geometric evidence. The larger gain from SAUE indicates that semantic ambiguity is particularly relevant in this setting. Combining both estimators through reliability-aware historical aggregation achieves an SR of 29.8\% and an SPL of 25.2\%, suggesting that the two sources provide useful information for selecting historical evidence.

RGTU further increases SR from 29.8\% to 30.8\% and SPL from 25.2\% to 26.4\%, while reducing NE from 40.5 to 40.1 meters. These improvements suggest that controlling target updates remains beneficial even after unreliable history has been downweighted. The full model achieves the best results across all four metrics, supporting the use of reliability during both historical aggregation and target prediction.

\begin{table}[!h]
\small
\centering

\newcolumntype{Y}{>{\centering\arraybackslash}X}

\caption{
\textbf{Comparison of visual encoders.} Results are reported on the Val-Unseen split of the original CityNav dataset. NE is measured in meters; SR, OSR, and SPL are percentages. $\Delta$ denotes SR differences relative to CLIP in percentage points.
}
\label{tab:remote2}

{
\setlength{\tabcolsep}{2pt}
\renewcommand{\arraystretch}{1.1}

\begin{tabularx}{\columnwidth}{
    >{\raggedright\arraybackslash}X
    !{\vrule width 0.8pt}
    YYYY
    !{\vrule width 0.4pt}
    Y
}

\noalign{\hrule height 1.2pt}

\rowcolor{lightgray}
\multicolumn{1}{c!{\vrule width 0.8pt}}{Methods}
& NE$\downarrow$
& SR$\uparrow$
& OSR$\uparrow$
& \multicolumn{1}{c!{\vrule width 0.4pt}}{SPL$\uparrow$}
& $\Delta$
\\

\hline\hline

\textit{\textbf{CLIP}}
& 55.87
& 14.05
& 34.15
& 10.46
& --
\\

\rowcolor{gray!10}
\textit{\textbf{DINOv2}}
& 55.32
& 17.46
& 32.81
& 15.09
& \textcolor{green(pigment)}{+3.41}
\\

\textit{\textbf{Darknet}}
& 57.30
& 19.50
& 33.50
& 16.60
& \textcolor{green(pigment)}{+5.45}
\\

\noalign{\hrule height 1.2pt}

\end{tabularx}

}

\end{table}

\noindent\textbf{2) Effect of different visual encoders.}
To examine the influence of visual representations, we evaluate CLIP~\cite{radford2021clip} and DINOv2~\cite{DINOv2} alongside our default Darknet encoder on the Val-Unseen split of the original CityNav dataset. All parameters of the CLIP and DINOv2 visual encoders remain frozen during training. As shown in \textcolor{mylinkcolor}{Table~\ref{tab:remote2}}, Darknet achieves the highest SR of 19.50\% and SPL of 16.60\%, exceeding CLIP by 5.45 and 6.14 percentage points and DINOv2 by 2.04 and 1.51 percentage points, respectively. DINOv2 yields the lowest NE, while CLIP achieves the highest OSR, indicating that the encoder ranking depends on the evaluation metric.

\section{CONCLUSION}
In this paper, we presented \textbf{\SURE}, a dual-source uncertainty-aware historical memory model for AVLN. The model estimates explicit semantic uncertainty from RGB--instruction alignment and implicit geometric uncertainty from instruction-conditioned depth evidence. These estimates guide historical aggregation to reduce the contribution of unreliable observations. We further introduced a reliability-guided temporal goal update that moderates abrupt target changes under low reliability without adding trainable parameters. Experiments on CityNav datasets show state-of-the-art performance across all evaluation splits, with larger gains on more difficult tasks. These results demonstrate the value of assessing historical reliability for aerial navigation.









\bibliographystyle{IEEETran}
\bibliography{main}

\end{document}